\documentclass{article}
\usepackage[preprint]{cpal_2027}
\usepackage[hyphens]{url}
\usepackage{graphicx}
\usepackage{amsmath,amssymb}
\usepackage{booktabs,colortbl,multirow}
\usepackage{caption,placeins}
\usepackage[most]{tcolorbox}
\newcommand{\revision}[1]{\textcolor{black}{#1}}

\title{ExAb-OPT: Reducing Exact-Payload Exposure in LLM-Based Optimization through Executable Abstraction}
\author{%
  \begin{tabular}{c}
    Zezhen Ding\textsuperscript{1}\qquad
    Tianlong Chen\textsuperscript{2}\qquad
    Jiheng Zhang\textsuperscript{1}\\
    \small\textsuperscript{1}The Hong Kong University of Science and Technology\\
    \small\textsuperscript{2}University of North Carolina at Chapel Hill
  \end{tabular}%
}

\begin{document}
\maketitle
\begin{abstract}
Automating the translation of operational requirements into executable
optimization programs can reduce the expert effort required to deploy
decision models across supply chains, production, and resource allocation.
Frontier LLMs provide strong formulation and code-generation capability, but
self-hosting them can impose substantial serving and maintenance costs, while
sending raw problems to hosted services exposes exact costs, capacities,
demands, and entity names. We introduce
\textbf{ExAb-OPT}, a model-adaptation-free inference-time framework that splits
these responsibilities. A locally deployable model performs the narrower task
of factoring numeric and entity payloads into modality-distinct symbolic
references while keeping their concrete mappings local. An external frontier LLM writes solver code
over the abstracted representation, and the client binds the required numeric
values only during local execution.

\revision{We evaluate ExAb-OPT on operations research (OR) problems using six
hosted models. In a controlled comparison with one hosted model, replacing
direct prompts with ExAb-OPT prompts reduces objective accuracy by only
2.78 percentage points, from 81.60\% to 78.82\%. Under the same change,
a fixed attacker recovers 24.03\% of exact
numeric targets, down from 77.38\% with direct prompts. At similar numeric
recovery rates, programs generated with ExAb-OPT reach the benchmark objective
more often than those generated with generic or rule-based masking.
These results suggest that a hosted model can write
optimization code using the roles and relationships of parameters, even when
the client supplies their exact values only at execution time.}
\end{abstract}

\section{Introduction}\label{sec:introduction}
Mathematical optimization supports decisions in supply chains, healthcare,
production, and resource allocation, but translating operational requirements
into variables, objectives, and constraints still demands substantial
expertise~\cite{wasserkrug2025enhancing}. LLMs can lower this modeling barrier
by turning natural-language descriptions into executable optimization
programs~\cite{ahmaditeshnizi2023optimus,xiao2023chain}.
\revision{Local solving is possible, but on the same tasks, a hosted model
given an abstracted prompt solves more problems correctly than a local 32B
model given the original prompt (Table~\ref{tab:multi-model-results}).}
Self-hosting frontier-scale models, in turn, moves their GPU memory,
serving, and continual-upgrade burden to the client. Hosted frontier services
therefore offer an attractive capability--deployment trade-off. Sending them
the raw problem, however, can disclose supplier and facility identities, unit
costs, capacities, demands, contractual bounds, and planned operations.

ExAb-OPT addresses this gap through asymmetric model allocation. It assigns
the difficult formulation and code-generation stage---inferring variables,
objectives, constraints, and executable solver logic---to an external frontier
LLM. A smaller local model performs only the narrower transformation: identify
exact numeric and entity payloads, replace them with stable placeholders, and
record their mappings. It neither formulates nor solves the optimization
problem and requires no OR-specific fine-tuning or reinforcement learning. We
instantiate this role with a non-fine-tuned Qwen3-32B, but the interface is not
tied to that size; evaluating smaller abstraction models remains future work.

Optimization prompts pose a harder problem than ordinary text sanitization.
Their sensitive fields are not incidental spans that can simply be removed:
they are operands in the model being constructed. A cost becomes an objective
coefficient, a capacity becomes a constraint bound, and an entity can define a
set element or table index. Generic deletion or independent replacement may
hide sensitive spans~\cite{albanese2023sanitization}, but does not by itself
preserve the references, ratios, and alignments needed for executable
optimization code. This creates the central
question of our work: can the computational structure cross an external LLM
boundary while mapped exact instance payloads remain local?

ExAb-OPT addresses this question by treating abstraction as an executable
interface rather than a redacted document. A local LLM rewrites exact values
and identifying entities as separate numeric and entity placeholders. It is
prompted to retain the surrounding formulas, tables, and optimization text,
while both concrete mappings remain on the client. The external LLM then
generates a formulation and solver code over this abstracted representation.
Only during local execution does the client bind the numeric references used
by the program; entity mappings remain local and are not consumed by solver
code. We call this mechanism \emph{executable late binding}: the external
service receives enough contextual structure to write a program, but not the
numeric mapping required to instantiate its coefficients and bounds.

\begin{figure*}[!t]
    \centering
    \includegraphics[width=\textwidth]{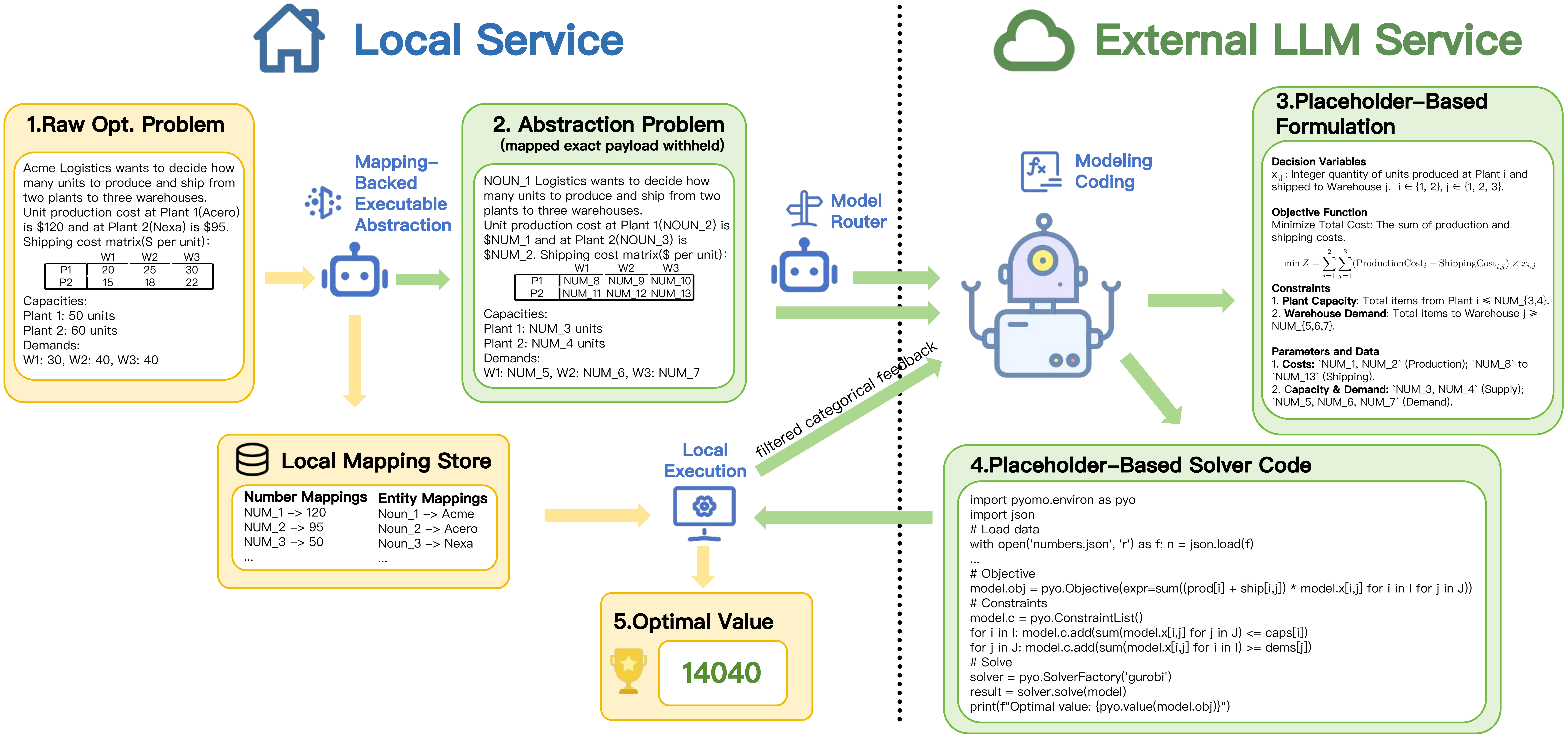}
    \caption{ExAb-OPT separates a solver-facing placeholder representation
    from client-resident instance payloads. Exact numeric values and identifying
    entity strings are replaced locally by \texttt{NUM\_*} and
    \texttt{NOUN\_*} placeholders; an external LLM generates formulation and
    code; the client binds the numeric mapping only during execution. The
    entity mapping remains local but is not required by solver code. The router
    is optional. ``Abstracted'' denotes the initial solver-facing
    representation with mapped exact payloads withheld.}
    \label{fig:framework}
\end{figure*}

Figure~\ref{fig:framework} illustrates the division of work. We fix the external
code-generation model in the controlled comparison. The router is optional.

Our evaluation jointly examines executed-program objective accuracy and
model-based reconstruction on the same 288 instances. The resulting trade-off
is more informative than removal rate alone: ExAb-OPT retains most of the
direct solver's objective accuracy, while generic and rule masking lose more
accuracy at similar exact-numeric attacker recall. Format-preserving and metric-noise
controls expose further costs of transforming optimization operands. Six
external solvers test whether the interface transfers across downstream
models; Table~\ref{tab:multi-model-results} and
Figure~\ref{fig:model-timeline} motivate why access to those frontier models is
useful. Published results for training-based open OR models provide cross-paper
context, whereas the fixed-Qwen same-instance experiment isolates the effect
of the solver-facing representation. Existing sanitization methods
primarily optimize token removal; an executable optimization interface must
instead keep placeholder identities stable and retain enough surrounding
formulas, table layout, and relational text for solver-code generation.

Our contributions are:
\begin{itemize}
    \item \textbf{Optimization-aware symbolic interface.} We factor
    instance-specific numeric and entity payloads into modality-distinct
    symbolic references, retain their concrete mappings on the client, and
    bind numeric values only during local execution. This leaves the
    computationally demanding formulation and code-generation stage external.
    \item \textbf{Optimization-specific representation.} Over a common local
    numeric-binding backend, ExAb-OPT achieves higher objective accuracy than
    generic and rule-based surface masking at comparable or lower fixed-attacker
    exact-payload recall.
    \item \textbf{Controlled boundary evaluation.} On common instances and
    targets, we measure objective accuracy, fixed-attacker reconstruction,
    pseudonymization and metric-noise controls, and portability across six
    external solvers, characterizing the executable-utility and exact-recovery
    trade-off at the initial prompt boundary.
\end{itemize}

\section{Related Work}\label{sec:related-work}
\paragraph{LLMs for optimization modeling.}
Translating operational requirements into solver-ready models is valuable
precisely because manual formulation requires scarce OR expertise
~\cite{wasserkrug2025enhancing}. Early benchmarks and systems studied
natural-language formulation~\cite{ramamonjison2023nl4opt,ahmed2024lm4opt};
later work expanded the target to complete models, executable programs, and
end-to-end solutions. OptiMUS iterates between formulation, code generation,
execution, and repair~\cite{ahmaditeshnizi2023optimus}, while
Chain-of-Experts and multi-stage agent systems decompose modeling and
verification among specialized roles
~\cite{xiao2023chain,mostajabdaveh2024optimization}. OptiBench and ORQA broaden
evaluation to richer optimization types and expert-written OR reasoning
~\cite{yangoptibench,mostajabdaveh2025evaluating}; AutoOpt and OptMATH further
expand executable and training-oriented resources
~\cite{sinhaautoopt,luoptmath}. This progression motivates access to the
strongest available solver model, but also makes the raw problem description
part of an externally processed prompt.

\paragraph{Specialized local models and inference-time improvement.}
A growing line of work narrows the capability gap through OR-specific
training. ORLM trains customizable optimization models, and LLMOPT combines a
unified formulation target with self-correction
~\cite{huang2025orlm,jiangllmopt}. ReSocratic and OptMATH synthesize modeling
data~\cite{yangoptibench,luoptmath}; OR-R1, MURKA, and Solver-Informed RL use
supervised or reinforcement learning with execution-derived signals
~\cite{ding2026or,xiemurka,chensolver}. DeepOR similarly develops an
OR-specific reasoning model~\cite{xiao2026deepor}. Complementary methods use
tree search to explore and refine candidate formulations
~\cite{astorgaautoformulation,liuoptitree}. These results show that smaller
self-hosted models can become stronger OR solvers, but typically through
task-specific data, training, or additional inference. ExAb-OPT takes a
different systems point: it keeps the local model's task narrow---identifying
and replacing instance payloads---while retaining a hosted frontier model for
the harder formulation and code-generation stage.

\paragraph{Prompt minimization and private inference.}
Text sanitization removes or substitutes sensitive spans through zero-shot
redaction, dedicated prompt sanitizers, or mediation across agent stages
~\cite{albanese2023sanitization,chong2024casper,ma2026bodhi}. Private-inference
systems instead protect representations under different trust and access
assumptions. These include forward-pass perturbation and split inference
~\cite{du2023dp,maisplit}, black-box private inference
~\cite{tong2025inferdpt}, MPC-minimized inference
~\cite{rathee2024marill}, confidential cloud prompting
~\cite{li2024confidential}, and locally encoded code generation
~\cite{nguyen2026noir}. Generic text sanitization does not directly address
the OR-specific requirement that repeated parameters, formulas, table
incidence, and code-time bindings remain usable after replacement. ExAb-OPT
therefore studies a task-specific prompt-minimization interface that withholds
exact optimization payloads from the initial hosted call while preserving
their computational references.

\paragraph{Collaborative local--cloud reasoning.}
AgentSymbiotic combines large and small web agents through iterative data
synthesis and distillation, and uses a hybrid mode to keep privacy-sensitive
tasks on the local model~\cite{zhang2026symbiotic}.
\revision{Zhang et al.~\cite{zhang2026collaborative} preserve the calculation
underlying a numerical question so that remotely generated Python code can be
reused with the original values. In OR modeling, the generated code must also
associate each parameter with the variables and constraints it governs, so
ExAb-OPT asks the local model to retain cues such as row and column labels
and binds numeric values during local execution.}
This optimization-specific late-binding interface is
orthogonal to generated-code defenses: executing model-produced code and
agent tool use introduce separate attack surfaces
~\cite{guo2024redcode,zhang2025asb}.

\section{Method}\label{sec:method}
\subsection{Optimization-Aware Placeholder Interface}

Let $x\in\mathcal{X}$ be a natural-language description whose intended
optimization problem is $\mathcal{P}(x)=(\mathcal{Z}_x,f_x)$. The target value
is
\begin{equation}
y^\star(x)=\operatorname*{opt}_{z\in\mathcal{Z}_x}f_x(z),
\end{equation}
where $\operatorname*{opt}\in\{\min,\max\}$. An LLM solver must therefore do
more than predict $y^\star(x)$: it must recover variables, constraints, and an
objective from $x$, encode them as an executable program, and obtain the target
through execution.

The same description contains an instance payload $s(x)$, such as exact costs,
capacities, demands, percentages, dates, and identifying entity names. These
fields cannot be removed independently because they participate in the
optimization structure. ExAb-OPT instead constructs an interface whose
public side contains modality-specific placeholders and whose private side
contains separate numeric and entity mappings:
\begin{equation}
\begin{aligned}
(\tilde{x},\pi_{\mathrm{num}},\pi_{\mathrm{ent}})
    &=\mathcal{A}(x),\\
(\phi,c)
    &=\mathcal{S}(\tilde{x}),\\
\hat{y}(x)
    &=\mathcal{E}(c,\pi_{\mathrm{num}}).
\end{aligned}
\end{equation}
Here $\mathcal{A}$ is the local abstraction pipeline, $\tilde{x}$ is the
solver-facing placeholder representation, and $\pi_{\mathrm{num}}$ and
$\pi_{\mathrm{ent}}$ retain numeric values and original entity strings,
respectively. The external solver $\mathcal{S}$ returns a formulation $\phi$
and code $c$, after which the local executor $\mathcal{E}$ binds
$\pi_{\mathrm{num}}$ and executes the program. The entity mapping remains
client-resident but is not consumed by the generated solver code. This
decomposition is intentionally asymmetric: $\mathcal{A}$ handles a constrained
data-transformation task, while the more capable $\mathcal{S}$ handles OR
semantics and program synthesis.

\subsection{Mapping-Backed Executable Abstraction}

The local abstraction model replaces two classes of payload. Numerical
parameters become references such as \texttt{NUM\_1}; identifying entities
become references such as \texttt{NOUN\_1}. The maps
$\pi_{\mathrm{num}}$ and $\pi_{\mathrm{ent}}$ retain the original values and
strings on the client. In our implementation, $\mathcal{A}$ is a
non-fine-tuned local Qwen3-32B model prompted to preserve formulas, units,
table alignment, repeated-reference identity, ratios, and index relationships.
This role is narrower than downstream formulation and code generation:
$\mathcal{A}$ transforms the representation, while the external model
constructs and solves the optimization program.

\paragraph{Optimization-specific design goals.}
The abstraction prompt targets four properties that token removal alone does
not enforce. \emph{Reference identity} asks repeated mentions of one parameter
to reuse the same placeholder. \emph{Context retention} asks a placeholder to
remain in the original formula, table position, and relational text.
\emph{Modality distinction} separates numeric payloads from identifying entity
strings through \texttt{NUM\_*} and \texttt{NOUN\_*}.
\emph{Numeric bindability} requires each numeric reference consumed by
generated code to resolve to a solver-ready client value.

The distinction is operational rather than cosmetic. Deleting a percent sign
changes a ratio constraint; independently replacing repeated values breaks
parameter identity; and placing row labels and coefficients in one numeric
placeholder stream shifts table incidence. ExAb-OPT treats each placeholder as
a modality-specific address rather than a blank token. The surrounding text,
operators, and layout provide the cues needed to define variables and
constraints.

\subsection{Interface Semantics and Failure Modes}

The triplet $(\tilde{x},\pi_{\mathrm{num}},\pi_{\mathrm{ent}})$ separates
solver-facing placeholders from private values. The representation
$\tilde{x}$ serializes placeholder modality and identity; coefficient, bound,
index, table-cell, and ratio roles are inferred from position and surrounding
context. The numeric mapping supplies values, while the entity mapping records
withheld surface strings for local auditing. Only the numeric mapping is
consumed during execution.

Failures occur at three layers: \emph{syntactic} (a key is missing or unusable),
\emph{structural} (multiplicity, alignment, or reference identity changes), and
\emph{semantic} (a valid reference denotes the wrong parameter or omits an
entity). Appendix~\ref{app:optimization-instance-audit} reports representative cases and automatic checks for
syntactic and numeric-structural consistency; semantic alignment requires
stronger validation.

\subsection{External Generation and Local Binding}

The external LLM infers variables, objectives, and constraints and generates
Pyomo code over the numeric placeholders. The client then binds the concrete
numeric values during execution; entity strings need not be restored. For
execution, the mapping remains client-resident and is not included in the
solver-facing prompt. We evaluate the resulting program using the 1\%
objective-accuracy metric defined below.

\subsection{Threat Model and Claim Boundary}

The trusted client controls $x$, the local abstraction model,
$\pi_{\mathrm{num}}$, $\pi_{\mathrm{ent}}$, and execution. We treat the
external service as
\emph{honest-but-curious}: it does not deliberately deviate from the
formulation-and-code protocol, but it may passively retain and analyze every
message it receives. Returned code is untrusted and is replayed only inside the
current restricted client environment. The measured initial-prompt view is
\begin{equation}
V_{\mathrm{init}}=\{\tilde{x}\}.
\end{equation}

Our claim concerns data minimization in this initial view: the client attempts
to withhold exact mapped payloads while exposing an optimization-aware
placeholder representation. We do not claim confidentiality for the full
interaction, differential privacy, cryptographic confidentiality, semantic
mapping correctness, or worst-case resistance to inference. Context can reveal
approximate scale or semantics, and repeated or auxiliary observations may
strengthen reconstruction. The attacker-recovery experiments operationalize
this initial-prompt claim boundary.

\section{Experiments}\label{sec:experiments}
The evaluation first asks why access to frontier LLM solvers remains useful
for optimization, and then examines the two sides of the proposed interface:
whether the abstracted representation still supports programs with accurate
executed objectives, and what payload the external service can recover from
that representation.
\begin{itemize}
    \item \textbf{RQ1}: What capability gap motivates assigning abstraction
    to a smaller local model while retaining a frontier LLM for formulation
    and code generation?
    \item \textbf{RQ2}: How much objective accuracy does the abstracted
    representation preserve, and does the interface transfer across external
    solvers?
    \item \textbf{RQ3}: How much exact instance payload remains recoverable
    from the solver-facing representation under a fixed model attacker?
\end{itemize}

\newcommand{\modelup}[1]{\textcolor{red}{$\uparrow$#1}}
\newcommand{\modeldown}[1]{\textcolor{blue}{$\downarrow$#1}}
\newcommand{\modelsame}[1]{\textcolor{gray}{--$0.00$}}
\begin{table*}[!t]
    \centering
    \small
    \renewcommand{\arraystretch}{0.94}
    \resizebox{\linewidth}{!}{\begin{tabular}{lccccccc}
        \toprule
        \rowcolor{blue!10}
        Model / Setting & NLP4LP & NL4OPT & IndustryOR & MAMO Co. &
        LogiOR & Macro & Micro \\
        \midrule
        \multicolumn{8}{c}{\textit{Learning-Based Methods}} \\
        \midrule
        ORLM (Llama3-8B) & --- & 85.7$^*$ & 38.0$^*$ & 37.4$^*$ & --- & --- & --- \\
        \rowcolor{gray!20}
        LLMOPT (Qwen2.5-14B) & 73.4$^*$ & 80.3$^*$ & 29.0$^*$ & 44.1$^*$ & --- & --- & --- \\
        OR-R1 (Qwen3-8B) & 84.6$^*$ & 88.3$^*$ & 35.3$^*$ & 49.9$^*$ & --- & --- & --- \\
        \midrule
        \multicolumn{8}{c}{\textit{Direct Solving}} \\
        \midrule
        \rowcolor{gray!20}
        \revision{Qwen3-32B (local)} & \revision{87.67} & \revision{84.38} &
        \revision{60.00} & \revision{61.76} & \revision{38.04} &
        \revision{66.37} & \revision{65.62} \\
        Qwen3.5-397B & 86.30 & 85.94 & 88.00 & 88.24 & 70.65 & 83.83 & 81.60 \\
        \rowcolor{gray!20}
        DeepSeek-V3.2 & 83.56 & 87.50 & 72.00 & 76.47 & 63.04 & 76.52 & 76.04 \\
        GPT-5.4-mini & 83.56 & 85.94 & 80.00 & 91.18 & 60.87 & 80.31 & 77.43 \\
        \rowcolor{gray!20}
        Gemini-2.5-Flash & 84.93 & 85.94 & 80.00 & 79.41 & 72.83 & 80.62 & 80.21 \\
        Grok-4.1-Fast & 86.30 & 85.94 & 80.00 & 88.24 & 68.48 & 81.79 & 80.21 \\
        \rowcolor{gray!20}
        Kimi-K2.5 & 84.93 & 85.94 & 72.00 & 88.24 & 65.22 & 79.26 & 78.13 \\
        Random Router & 85.48 & 85.94 & 82.40 & 86.47 & 70.00 & 82.06 & 80.49 \\
        \midrule
        \multicolumn{8}{c}{\textit{Abstracted-Prompt Solving}} \\
        \midrule
        Qwen3.5-397B & 84.93\modeldown{1.37} & 89.06\modelup{3.12} & 84.00\modeldown{4.0} & 88.24\modelsame{0.00} & 61.96\modeldown{8.69} & 81.64\modeldown{2.19} & 78.82\modeldown{2.78} \\
        \rowcolor{gray!20}
        DeepSeek-V3.2 & 86.30\modelup{2.74} & 85.94\modeldown{1.56} & 72.00\modelsame{0.00} & 85.29\modelup{8.82} & 63.04\modelsame{0.00} & 78.52\modelup{2.00} & 77.43\modelup{1.39} \\
        GPT-5.4-mini & 84.93\modelup{1.37} & 85.94\modelsame{0.00} & 64.00\modeldown{16.0} & 85.29\modeldown{5.89} & 50.00\modeldown{10.87} & 74.03\modeldown{6.28} & 72.22\modeldown{5.21} \\
        \rowcolor{gray!20}
        Gemini-2.5-Flash & 86.30\modelup{1.37} & 89.06\modelup{3.12} & 76.00\modeldown{4.0} & 61.76\modeldown{17.65} & 57.61\modeldown{15.22} & 74.15\modeldown{6.47} & 73.96\modeldown{6.25} \\
        Grok-4.1-Fast & 86.30\modelsame{0.00} & 84.38\modeldown{1.56} & 68.00\modeldown{12.0} & 82.35\modeldown{5.89} & 64.13\modeldown{4.35} & 77.03\modeldown{4.76} & 76.74\modeldown{3.47} \\
        \rowcolor{gray!20}
        Kimi-K2.5 & 84.93\modelsame{0.00} & 85.94\modelsame{0.00} & 64.00\modeldown{8.0} & 85.29\modeldown{2.95} & 58.70\modeldown{6.52} & 75.77\modeldown{3.49} & 75.00\modeldown{3.13} \\
        Random Router & 85.48\modelsame{0.00} & 87.81\modelup{1.87} & 78.40\modeldown{4.0} & 82.35\modeldown{4.12} & 59.35\modeldown{10.65} & 78.68\modeldown{3.38} & 76.67\modeldown{3.82} \\
        \bottomrule
    \end{tabular}}
    \caption{Objective accuracy (\%) under direct and abstracted prompts.
    Macro averages the five benchmarks; Micro aggregates all 288 tasks.
    Random Router averages five seeds. \revision{Starred values are published
    per-benchmark results. Dashes indicate missing scores or aggregates not
    available for our evaluation set.}}
    \label{tab:multi-model-results}
\end{table*}

\subsection{Benchmarks}
Following AlphaOPT's public collection~\cite{kongalphaopt}, we evaluate 288
instances: NLP4LP (73), NL4OPT (64), IndustryOR (25), MAMO ComplexLP (34), and
LogiOR (92)~\cite{ahmaditeshnizi2023optimus,ramamonjison2023nl4opt,huang2025orlm,huang2024mamo,yang2025automated}.
The supplementary literal-recovery probe uses synthetic Privasis-derived
documents~\cite{kim2026privasis}.

\subsection{Experimental Setup}
Sensitive numbers and entities are abstracted locally with
Qwen3-32B~\cite{yang2025qwen3}. The downstream pool contains
Qwen3.5-397B, DeepSeek-V3.2, GPT-5.4-mini, Gemini-2.5-Flash,
Grok-4.1-Fast, and Kimi-K2.5. Our primary controlled comparison fixes
Qwen3.5-397B~\cite{qwen35blog} \revision{as the external code generator.
It produces Pyomo code from either prompt, and the client executes the code
to obtain the objective value.} We use all six models to test interface
portability.

The same-instance comparison additionally includes Generic Masking, Rule
Masking, deterministic format-preserving pseudonymization (FPE), and metric
noise (mLDP-style) numeric perturbation with $\epsilon=1$. FPE preserves the
surface type and format of numeric and entity targets and reverses the
pseudonyms locally before execution. The mLDP-style baseline samples numeric
surrogates with a finite-domain metric exponential mechanism; entity pseudonyms
are reversed locally, but perturbed numerics are not. These two mechanisms use
the common oracle target spans to isolate the transformation from sensitive-span
detection. All six representations use Qwen3.5-397B as solver, the same
restricted local executor, and the same objective-scoring rule.

\paragraph{Controlled representation arms.}
Direct exposes the source text. Generic and Rule Masking replace detected
surface spans; like ExAb-OPT, both retain a client-side numeric mapping and use
the same local numeric-binding interface. Their controlled difference is how
the solver-facing representation is constructed: Generic
Masking uses a non-OR-aware LLM instruction, Rule Masking applies deterministic
surface rules, and ExAb-OPT prompts for optimization roles and relations. FPE
applies a deterministic keyed rotation over the decimal digits of each numeric
target while preserving punctuation and display width; its numeric and entity
surrogates are reversed in returned code before local execution. The mLDP-style
arm samples a numeric surrogate with probability proportional to
$\exp(-\epsilon d)$, where $d$ is absolute distance in the least-significant
displayed unit; entity pseudonyms are reversible, whereas the perturbed
numerics are executed as received. FPE and mLDP-style use the common oracle
target spans, so they isolate the transformation rather than span detection.
The latter uses a format-compatible, input-local truncated candidate domain
and is therefore a metric-noise control, not a claimed end-to-end local-DP
guarantee.

We evaluate all 288 generated representations. The reported accuracy and
attacker recovery characterize representation-level behavior
under full dataset coverage, with reconstruction focused on the initial
solver-facing representation.

\begin{figure*}[t]
    \centering
    \includegraphics[width=\linewidth]{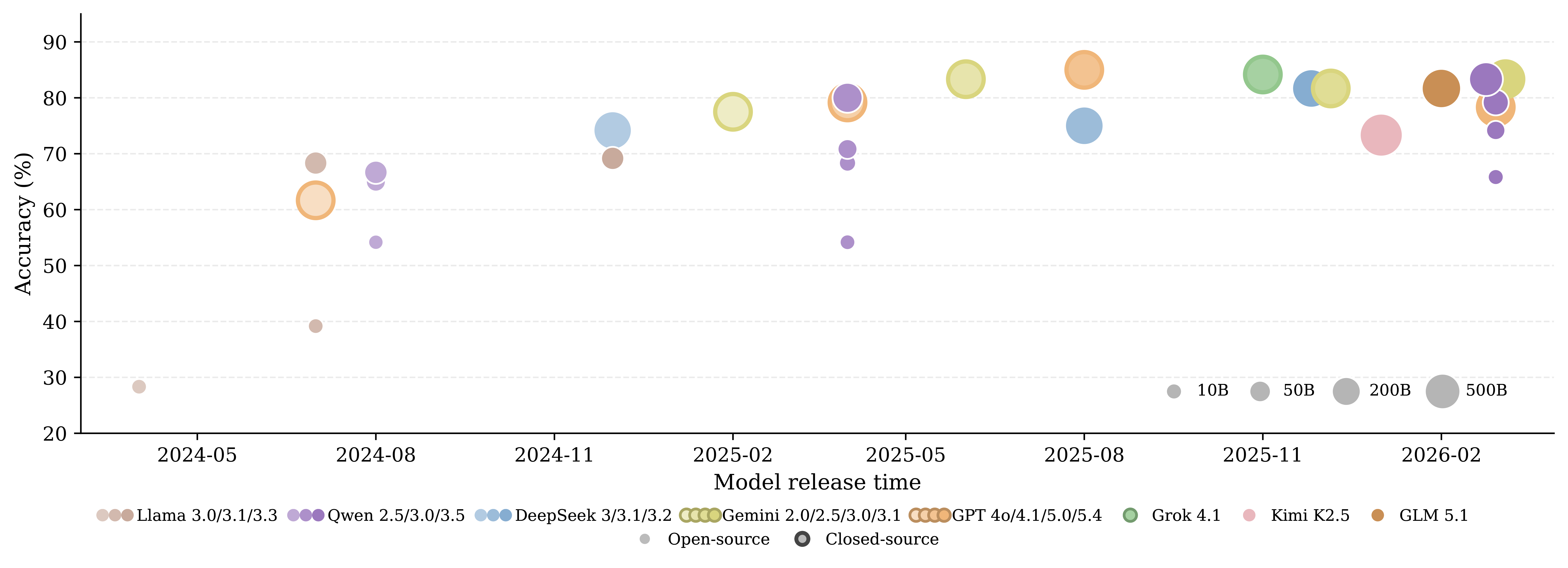}
    \caption{Optimization-solving accuracy by model release time. Color denotes
    model family, marker size denotes approximate model scale, and boundary
    style denotes access. Later frontier releases generally occupy the
    higher-accuracy region, motivating access to evolving external solvers
    while exact bindings remain local. The plot provides descriptive
    cross-model context.}
    \label{fig:model-timeline}
\end{figure*}

\subsection{Metrics}
For each instance, $\hat{y}(x)$ is obtained by running the generated Pyomo
program in the restricted local executor. Objective accuracy is the fraction
whose executed objective falls within a relative tolerance $\tau$:
\begin{equation}
\mathrm{Acc}(\mathcal{D})
=
\frac{1}{|\mathcal{D}|}
\sum_{x \in \mathcal{D}}
\mathbf{1}\left[
\frac{|\hat{y}(x)-y^\star(x)|}{|y^\star(x)|+\epsilon} \le \tau
\right].
\end{equation}
Here $\epsilon$ is a small constant and $\tau=0.01$. We report both
\emph{macro} accuracy, the unweighted mean of five benchmark accuracies, and
\emph{micro} accuracy, the fraction correct over all 288 instances.

Our primary model-matched reconstruction attack covers all 288 instances and
the six solver-facing representations above. We construct a method-independent
target inventory from the original problem statements: DeepSeek-V3.2 first
identifies candidate numeric and entity payloads, which are then manually
screened before attack evaluation. The resulting frozen inventory contains
5,942 finite numeric targets and 704 normalized entity targets and is shared
across all six representations. It is constructed independently of ExAb-OPT
mappings and method-specific outputs. A Qwen3.5-397B attacker predicts hidden
numbers and entities, which we score against this inventory.
Numeric and entity recovery use one-to-one matching. Malformed attacker outputs
remain in the full denominator and contribute zero recovered targets. A maximum
bipartite matching prevents one prediction from receiving credit for multiple
repeated targets. With target multiset $T_i$, attacker multiset
$\widehat{T}_i$, and match relation $R$, target-level micro recovery is
\begin{equation}
\mathrm{Rec}(R)=
\frac{\sum_i\left|\operatorname{MaxMatch}(T_i,\widehat{T}_i;R)\right|}
{\sum_i|T_i|}.
\end{equation}
For both numeric and entity recovery, $R$ requires normalized exact matching.
Thus all six arms share the same client inventory, and parse failures cannot
improve a method by shrinking its denominator. These quantities are
\emph{fixed-attacker recovery
recalls}: targets successfully returned by Qwen3.5-397B under this protocol.
Their absolute level also reflects extraction, output formatting, parsing, and
public-benchmark priors. Our comparisons therefore use matched differences
under the same attacker and frozen inventory. For the compact main comparison,
we report
$\mathrm{MeanAttackerRec}=(\mathrm{Rec}^{\mathrm{exact}}_{\mathrm{num}}+
\mathrm{Rec}^{\mathrm{exact}}_{\mathrm{entity}})/2$, an equal-weight mean
across the numeric and entity modalities rather than a pooled target
denominator.

\section{Results}\label{sec:results}
\subsection{External-Solver Capability Comparison (RQ1)}
ExAb-OPT assigns the narrower abstraction task to a locally deployable model
while reserving formulation and code generation for a frontier solver.
\revision{On the same tasks (Table~\ref{tab:multi-model-results}), objective
accuracy rises from 65.62\% when local Qwen3-32B generates the code directly
to 78.82\% when it abstracts the prompt and hosted Qwen3.5-397B generates the code.}

Table~\ref{tab:multi-model-results} and Figure~\ref{fig:model-timeline} provide
two complementary pieces of evidence for this allocation. First,
Table~\ref{tab:multi-model-results}
\revision{lists published per-benchmark results for ORLM, LLMOPT, and OR-R1
alongside our six frontier models. These scores provide context rather than
a direct ranking because the test sets and inference settings differ.}

Second, Figure~\ref{fig:model-timeline} places optimization-solving accuracy
in release-time context. Across model families, recent frontier releases
generally occupy the higher-accuracy region. Self-hosting a comparable solver
would transfer its serving and upgrade burden to the client. Keeping only the
narrower abstraction role local instead lets a client use evolving hosted
capability without retraining the interface or disclosing exact bindings.

\begin{figure}[!t]
    \centering
    \begin{minipage}[t]{0.47\linewidth}
        \vspace{0pt}
        \centering
        \includegraphics[width=\linewidth]{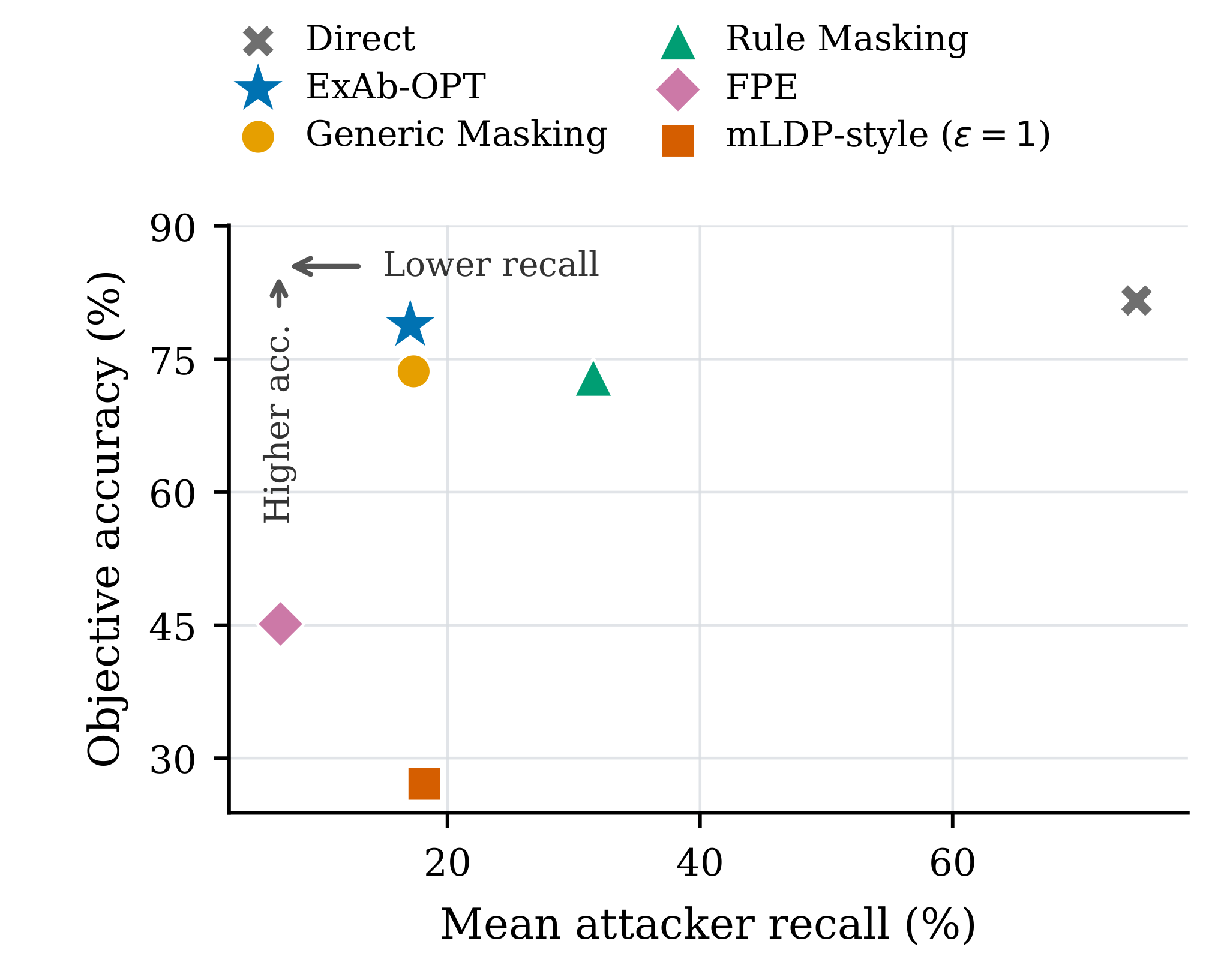}
        \captionof{figure}{Objective accuracy versus the fixed Qwen3.5-397B
        attacker's mean exact-recovery recall (288 tasks). The x-axis equally
        averages numeric/entity recall; upper-left is preferable.}
        \label{fig:utility-exposure-tradeoff}
    \end{minipage}\hfill
    \begin{minipage}[t]{0.50\linewidth}
        \vspace{0pt}
        \centering
        \small
        \setlength{\tabcolsep}{3pt}
        \renewcommand{\arraystretch}{1.02}
        \begin{tabular}{lcccc}
            \toprule
            \rowcolor{blue!10}
Method & \shortstack{Acc.\\$\uparrow$} &
\shortstack{Exact\\Rec.\ $\downarrow$} &
\shortstack{Entity\\Rec.\ $\downarrow$} &
\shortstack{Mean\\Rec.\ $\downarrow$} \\
            \midrule
            Direct          & 81.60 & 77.38 & 71.73 & 74.56 \\
            \rowcolor{gray!20}
            ExAb-OPT        & 78.82 & 24.03 & 10.09 & 17.06 \\
            Generic Masking & 73.61 & 23.43 & 11.22 & 17.32 \\
            \rowcolor{gray!20}
            Rule Masking    & 72.92 & 23.48 & 39.63 & 31.55 \\
            FPE             & 45.14 & 13.14 & 0.43 & 6.78 \\
            \rowcolor{gray!20}
            mLDP ($\epsilon=1$) & 27.08 & 35.19 & 1.14 & 18.16 \\
            \bottomrule
        \end{tabular}
        \captionof{table}{Same-288 comparison (\%). Acc. uses the 1\%
        criterion; recovery is fixed-Qwen-attacker target recall. Mean Rec.
        equally averages exact numeric/entity recall; full metrics are in the
        appendix (Table~\ref{tab:unified-sixway-supp}).}
        \label{tab:unified-sixway}
    \end{minipage}
\end{figure}
\subsection{Accuracy Preservation under Executable Abstraction (RQ2)}
With Qwen3.5-397B fixed, abstraction changes macro objective accuracy from
83.83\% to 81.64\% and micro objective accuracy from 81.60\% to 78.82\%.
The matched abstraction gap is therefore 2.19 macro points or 2.78 micro
points.

Table~\ref{tab:multi-model-results} tests the same abstraction interface with
six external solvers and a sampled random router. Abstracted-prompt macro
accuracy ranges from 74.03\% to 81.64\%, but the effect is model-dependent:
DeepSeek improves by 2.00 points, Gemini drops by 6.47 points, and the router
changes from 82.06/80.49\% Direct Macro/Micro to 78.68/76.67\%. Only matched
Direct--ExAb rows isolate the representation effect.

\subsection{Fixed-Attacker Exact-Recovery Evaluation (RQ3)}
\revision{Pooling the 5,942 numeric targets across all 288 instances, the fixed
attacker recovers 77.38\% of their exact values from Direct prompts and 24.03\%
from ExAb-OPT prompts, a reduction of 53.35 percentage points.}
Because Direct visibly contains the targets yet yields only 77.38\%, these
scores reflect attacker extraction behavior as well as prompt content.

Table~\ref{tab:unified-sixway} and
Figure~\ref{fig:utility-exposure-tradeoff} summarize the modality-balanced
accuracy--recall trade-off under one solver and target inventory. ExAb-OPT,
Generic Masking, and Rule Masking use their own detection and numeric mappings;
FPE and mLDP-style use oracle spans. The experiment compares complete
representations through their accuracy--recovery operating points.

\revision{ExAb-OPT exceeds Generic Masking by 5.21 percentage points in objective
accuracy (78.82\% versus 73.61\%) at similar mean attacker recall (17.06\%
versus 17.32\%). Relative to Rule Masking, ExAb-OPT lowers mean recall by
14.50 points and raises accuracy by 5.90 points.} FPE lowers recall further but
loses 33.68 accuracy points, while mLDP-style has similar recall to ExAb-OPT
but only 27.08\% accuracy. \revision{Appendix Tables~\ref{tab:generic-masking-cases}
and~\ref{tab:rule-masking-cases} show how the masking methods represent the
same problems.}

\paragraph{Overall empirical picture.}
Together, the RQs support the intended division of labor: local abstraction
retains hosted frontier capability, while the matched interface trades 2.78
micro accuracy points for substantially lower fixed-attacker exact recovery
and outperforms surface masking at similar recall. This supports exact-payload
data minimization with executable utility at the initial prompt boundary.

\section{Conclusion}\label{sec:conclusion}
ExAb-OPT addresses a capability--deployment gap in LLM-based optimization.
It keeps the narrower abstraction task on a smaller local model, delegates
formulation and code generation to a hosted frontier LLM, and binds exact
numeric payloads during local execution.

On the same 288 instances, ExAb-OPT retains 78.82\% objective accuracy,
versus 81.60\% under Direct, while reducing fixed-attacker exact-numeric recall
from 77.38\% to 24.03\%. At nearly identical mean attacker recall, it retains
5.21 more accuracy points than Generic Masking. Across six external solvers,
abstracted-prompt macro accuracy is 74.03--81.64\%, showing that the interface
transfers across downstream models. Published small-model results and the
model timeline provide contextual motivation for this allocation. The
resulting contribution is an optimization-specific representation and
late-binding mechanism for retaining hosted solver capability while exact
bindings remain local.

Future work should evaluate smaller local abstraction models, stronger
reconstruction attacks, semantic parameter alignment, and complete
interaction transcripts.

\clearpage
\bibliography{bib/references}

@inproceedings{ramamonjison2023nl4opt,
  title={Nl4opt competition: Formulating optimization problems based on their natural language descriptions},
  author={Ramamonjison, Rindranirina and Yu, Timothy and Li, Raymond and Li, Haley and Carenini, Giuseppe and Ghaddar, Bissan and He, Shiqi and Mostajabdaveh, Mahdi and Banitalebi-Dehkordi, Amin and Zhou, Zirui and others},
  booktitle={NeurIPS 2022 competition track},
  pages={189--203},
  year={2022},
}

@inproceedings{xiao2023chain,
  title={Chain-of-Experts: When {LLM}s Meet Complex Operations Research Problems},
  author={Xiao, Ziyang and Zhang, Dongxiang and Wu, Yangjun and Xu, Lilin and Wang, Yuan Jessica and Han, Xiongwei and Fu, Xiaojin and Zhong, Tao and Zeng, Jia and Song, Mingli and others},
  booktitle={The Twelfth International Conference on Learning Representations},
  year={2024}
}

@inproceedings{huang2024mamo,
  title={{LLM}s for Mathematical Modeling: Towards Bridging the Gap between Natural and Mathematical Languages},
  author={Huang, Xuhan and Shen, Qingning and Hu, Yan and Gao, Anningzhe and Wang, Benyou},
  booktitle={Findings of the Association for Computational Linguistics: NAACL 2025},
  pages={2678--2710},
  year={2025},
  doi={10.18653/v1/2025.findings-naacl.146}
}

@inproceedings{yangoptibench,
  title={OptiBench Meets ReSocratic: Measure and Improve LLMs for Optimization Modeling},
  author={Yang, Zhicheng and Wang, Yiwei and Huang, Yinya and Guo, Zhijiang and Shi, Wei and Han, Xiongwei and Feng, Liang and Song, Linqi and Liang, Xiaodan and Tang, Jing},
  booktitle={The Thirteenth International Conference on Learning Representations},
  year={2025}
}

@inproceedings{luoptmath,
  title={OptMATH: A Scalable Bidirectional Data Synthesis Framework for Optimization Modeling},
  author={Lu, Hongliang and Xie, Zhonglin and Wu, Yaoyu and Ren, Can and Chen, Yuxuan and Wen, Zaiwen},
  booktitle={Forty-second International Conference on Machine Learning},
  year={2025}
}

@inproceedings{sinhaautoopt,
  title={AutoOpt: A Dataset and a Unified Framework for Automating Optimization Problem Solving},
  author={Sinha, Ankur and Arora, Shobhit and Pujara, Dhaval},
  booktitle={The Thirty-ninth Annual Conference on Neural Information Processing Systems Datasets and Benchmarks Track},
  year={2025}
}

@inproceedings{mostajabdaveh2025evaluating,
  title={Evaluating llm reasoning in the operations research domain with orqa},
  author={Mostajabdaveh, Mahdi and Yu, Timothy Tin Long and Dash, Samarendra Chandan Bindu and Ramamonjison, Rindra and Byusa, Jabo Serge and Carenini, Giuseppe and Zhou, Zirui and Zhang, Yong},
  booktitle={Proceedings of the AAAI Conference on Artificial Intelligence},
  volume={39},
  pages={24902--24910},
  year={2025}
}

@article{ahmed2024lm4opt,
  title={LM4OPT: Unveiling the potential of Large Language Models in formulating mathematical optimization problems},
  author={Ahmed, Tasnim and Choudhury, Salimur},
  journal={INFOR: Information Systems and Operational Research},
  volume={62},
  number={4},
  pages={559--572},
  year={2024},
  publisher={Taylor \& Francis}
}

@article{huang2025orlm,
  title={Orlm: A customizable framework in training large models for automated optimization modeling},
  author={Huang, Chenyu and Tang, Zhengyang and Hu, Shixi and Jiang, Ruoqing and Zheng, Xin and Ge, Dongdong and Wang, Benyou and Wang, Zizhuo},
  journal={Operations Research},
  volume={73},
  number={6},
  pages={2986--3009},
  year={2025},
  publisher={INFORMS}
}

@inproceedings{jiangllmopt,
  title={LLMOPT: Learning to Define and Solve General Optimization Problems from Scratch},
  author={Jiang, Caigao and Shu, Xiang and Qian, Hong and Lu, Xingyu and Zhou, Jun and Zhou, Aimin and Yu, Yang},
  booktitle={The Thirteenth International Conference on Learning Representations},
  year={2025}
}

@inproceedings{chensolver,
  title={Solver-Informed RL: Grounding Large Language Models for Authentic Optimization Modeling},
  author={Chen, Yitian and Xia, Jingfan and Shao, Siyu and Ge, Dongdong and Ye, Yinyu},
  booktitle={The Thirty-ninth Annual Conference on Neural Information Processing Systems},
  year={2025}
}

@inproceedings{xiemurka,
  title={MURKA: Multi-Reward Reinforcement Learning with Knowledge Alignment for Optimization Tasks},
  author={Xie, Wantong and Hu, Yi-Xiang and Xu, Jieyang and Wu, Feng and Li, Xiangyang},
  booktitle={The Thirty-ninth Annual Conference on Neural Information Processing Systems},
  year={2025}
}

@inproceedings{ding2026or,
  title={OR-R1: Automating modeling and solving of operations research optimization problem via test-time reinforcement learning},
  author={Ding, Zezhen and Tan, Zhen and Zhang, Jiheng and Chen, Tianlong},
  booktitle={Proceedings of the AAAI Conference on Artificial Intelligence},
  volume={40},
  pages={228--236},
  doi={10.1609/aaai.v40i1.36983},
  year={2026}
}

@inproceedings{xiao2026deepor,
  title={DeepOR: A Deep Reasoning Foundation Model for Optimization Modeling},
  author={Xiao, Ziyang and Wang, Yuan Jessica and Han, Xiongwei and Guan, Shisi and Zhu, Jingyan and Xie, Jingrong and Xu, Lilin and Wu, Han and Yu, Wing Yin and Liu, Zehua and Fu, Xiaojin and Chen, Gang and Zhang, Dongxiang},
  booktitle={Proceedings of the AAAI Conference on Artificial Intelligence},
  volume={40},
  pages={34052--34060},
  doi={10.1609/aaai.v40i40.40699},
  year={2026}
}

@article{ahmaditeshnizi2023optimus,
  title={OptiMUS: Optimization Modeling Using {MIP} Solvers and Large Language Models},
  author={AhmadiTeshnizi, Ali and Gao, Wenzhi and Udell, Madeleine},
  journal={arXiv preprint arXiv:2310.06116},
  year={2023}
}

@inproceedings{kongalphaopt,
  title={AlphaOPT: Formulating Optimization Programs with Self-Improving LLM Experience Library},
  author={Kong, Minwei and Qu, Ao and Guo, Xiaotong and Ouyang, Wenbin and Jiang, Chonghe and Zheng, Han and Ma, Yining and Zhuang, Dingyi and Tang, Yuhan and Li, Junyi and others},
  booktitle={NeurIPS Workshop on GPU-Accelerated and Scalable Optimization},
  year={2025}
}

@inproceedings{liuoptitree,
  title={OptiTree: Hierarchical Thoughts Generation with Tree Search for LLM Optimization Modeling},
  author={Liu, Haoyang and Wang, Jie and Cai, Yuyang and Han, Xiongwei and Kuang, Yufei and HAO, Jianye},
  booktitle={The Thirty-ninth Annual Conference on Neural Information Processing Systems},
  year={2025}
}

@inproceedings{astorgaautoformulation,
  title={Autoformulation of Mathematical Optimization Models Using LLMs},
  author={Astorga, Nicol{\'a}s and Liu, Tennison and Xiao, Yuanzhang and van der Schaar, Mihaela},
  booktitle={Forty-second International Conference on Machine Learning},
  year={2025}
}

@article{mostajabdaveh2024optimization,
  title={Optimization modeling and verification from problem specifications using a multi-agent multi-stage LLM framework},
  author={Mostajabdaveh, Mahdi and Yu, Timothy T and Ramamonjison, Rindranirina and Carenini, Giuseppe and Zhou, Zirui and Zhang, Yong},
  journal={INFOR: Information Systems and Operational Research},
  volume={62},
  number={4},
  pages={599--617},
  year={2024},
  publisher={Taylor \& Francis}
}

@article{yang2025automated,
  title={{ORThought}: Benchmarking and Automating Logistics Optimization Modeling via Structured {LLM} Reasoning},
  author={Yang, Beinuo and Zhou, Qishen and Li, Junyi and Su, Chenxing and Angeloudis, Panagiotis and Hu, Simon},
  journal={Artificial Intelligence for Transportation},
  volume={6},
  pages={100059},
  year={2026},
  doi={10.1016/j.ait.2026.100059}
}

@article{kim2026privasis,
  title={Privasis: Synthesizing the Largest ``Public'' Private Dataset from Scratch},
  author={Kim, Hyunwoo and Mireshghallah, Niloofar and Duan, Michael and Xin, Rui and Li, Shuyue Stella and Jung, Jaehun and Acuna, David and Pang, Qi and Xiao, Hanshen and Suh, G Edward and others},
  journal={arXiv preprint arXiv:2602.03183},
  year={2026}
}

@article{tong2025inferdpt,
  title={{InferDPT}: Privacy-Preserving Inference for Closed-Box Large Language Models},
  author={Tong, Meng and Chen, Kejiang and Zhang, Jie and Qi, Yuang and Zhang, Weiming and Yu, Nenghai and Zhang, Tianwei and Zhang, Zhikun},
  journal={IEEE Transactions on Dependable and Secure Computing},
  volume={22},
  number={5},
  pages={4625--4640},
  year={2025},
  doi={10.1109/TDSC.2025.3550389},
  publisher={IEEE}
}

@inproceedings{maisplit,
  title={Split-and-Denoise: Protect large language model inference with local differential privacy},
  author={Mai, Peihua and Yan, Ran and Huang, Zhe and Yang, Youjia and Pang, Yan},
  booktitle={Forty-first International Conference on Machine Learning},
  year={2024},
}

@inproceedings{du2023dp,
  title={Dp-forward: Fine-tuning and inference on language models with differential privacy in forward pass},
  author={Du, Minxin and Yue, Xiang and Chow, Sherman SM and Wang, Tianhao and Huang, Chenyu and Sun, Huan},
  booktitle={Proceedings of the 2023 ACM SIGSAC Conference on Computer and Communications Security},
  pages={2665--2679},
  year={2023}
}

@article{rathee2024marill,
  title={MPC-Minimized Secure LLM Inference},
  author={Rathee, Deevashwer and Li, Dacheng and Stoica, Ion and Zhang, Hao and Popa, Raluca},
  journal={arXiv preprint arXiv:2408.03561},
  year={2024}
}

@article{li2024confidential,
  title={Confidential Prompting: Protecting User Prompts from Cloud LLM Providers},
  author={Gim, In and Li, Caihua and Zhong, Lin},
  journal={arXiv preprint arXiv:2409.19134},
  year={2024}
}

@inproceedings{wasserkrug2025enhancing,
  title={Enhancing Decision Making Through the Integration of Large Language Models and Operations Research Optimization},
  author={Wasserkrug, Segev and Boussioux, Leonard and den Hertog, Dick and Mirzazadeh, Farzaneh and Birbil, {\c{S}}. {\.I}lker and Kurtz, Jannis and Maragno, Donato},
  booktitle={Proceedings of the AAAI Conference on Artificial Intelligence},
  volume={39},
  pages={28643--28650},
  doi={10.1609/aaai.v39i27.35090},
  year={2025}
}

@article{albanese2023sanitization,
  title={Text Sanitization Beyond Specific Domains: Zero-Shot Redaction and Substitution with Large Language Models},
  author={Albanese, Federico and Ciolek, Daniel and D'Ippolito, Nicolas},
  journal={arXiv preprint arXiv:2311.10785},
  year={2023}
}

@inproceedings{chong2024casper,
  title={Casper: Prompt Sanitization for Protecting User Privacy in Web-Based Large Language Models},
  author={Chong, Chun Jie and Hou, Chenxi and Yao, Zhihao and Talebi, Seyed Mohammadjavad Seyed},
  booktitle={2025 IEEE International Conference on Cyber Security and Cloud Computing},
  doi={10.1109/CSCloud66326.2025.00027},
  year={2025}
}

@inproceedings{zhang2026collaborative,
  title={Collaborative LLM Numerical Reasoning with Local Data Protection},
  author={Zhang, Min and Lu, Yuzhe and Zhou, Yun and Xu, Panpan and Cheong, Lin Lee and Lu, Chang-Tien and Wang, Haozhu},
  booktitle={Proceedings of the AAAI Conference on Artificial Intelligence},
  volume={40},
  pages={34772--34780},
  doi={10.1609/aaai.v40i41.40779},
  year={2026}
}

@article{ma2026bodhi,
  title={BodhiPromptShield: Pre-Inference Prompt Mediation for Suppressing Privacy Propagation in LLM/VLM Agents},
  author={Ma, Bo and Wu, Jinsong and Yan, Weiqi},
  journal={arXiv preprint arXiv:2604.05793},
  year={2026}
}

@inproceedings{nguyen2026noir,
  title={{NOIR}: Privacy-Preserving Generation of Code with Open-Source LLMs},
  author={Nguyen, Khoa and Ton, That Khiem and Phan, NhatHai and Khalil, Issa and Tran, Khang and Borcea, Cristian and Jin, Ruoming and Khreishah, Abdallah and Thai, My T.},
  booktitle={35th USENIX Security Symposium},
  year={2026}
}

@inproceedings{guo2024redcode,
  title={{RedCode}: Risky Code Execution and Generation Benchmark for Code Agents},
  author={Guo, Chengquan and Liu, Xun and Xie, Chulin and Zhou, Andy and Zeng, Yi and Lin, Zinan and Song, Dawn and Li, Bo},
  booktitle={Advances in Neural Information Processing Systems},
  volume={37},
  pages={106190--106236},
  year={2024}
}

@inproceedings{zhang2025asb,
  title={Agent Security Bench ({ASB}): Formalizing and Benchmarking Attacks and Defenses in {LLM}-based Agents},
  author={Zhang, Hanrong and Huang, Jingyuan and Mei, Kai and Yao, Yifei and Wang, Zhenting and Zhan, Chenlu and Wang, Hongwei and Zhang, Yongfeng},
  booktitle={The Thirteenth International Conference on Learning Representations},
  year={2025}
}

@article{yang2025qwen3,
  title={Qwen3 Technical Report},
  author={Yang, An and Li, Anfeng and Yang, Baosong and Zhang, Beichen and Hui, Binyuan and Zheng, Bo and Yu, Bowen and Gao, Chang and Huang, Chengen and Lv, Chenxu and others},
  journal={arXiv preprint arXiv:2505.09388},
  year={2025}
}

@misc{qwen35blog,
    title = {Qwen3.5: Towards Native Multimodal Agents},
    url = {https://qwen.ai/blog?id=qwen3.5},
    author = {{Qwen Team}},
    month = {February},
    year = {2026}
}

@inproceedings{zhang2026symbiotic,
  title={Symbiotic Cooperation for Web Agents: Harnessing Complementary Strengths of Large and Small {LLM}s},
  author={Zhang, Ruichen and Qiu, Mufan and Tan, Zhen and Zhang, Mohan and Lu, Xiaopeng and Peng, Jie and Xu, Kaidi and Agudelo, Leandro Z. and Qian, Peter Zhenghao and Chen, Tianlong},
  booktitle={Conference on Parsimony and Learning},
  series={Proceedings of Machine Learning Research},
  volume={328},
  pages={375--427},
  year={2026},
  publisher={PMLR},
  url={https://proceedings.mlr.press/v328/zhang26a.html}
}
\clearpage
\appendix
\section{Additional Experiments and Implementation Details}
\setcounter{table}{0}
\setcounter{figure}{0}
\renewcommand{\thetable}{S\arabic{table}}
\renewcommand{\thefigure}{S\arabic{figure}}
This appendix follows the three research questions in the main paper. It
first reports the full same-instance utility and reconstruction results,
followed by the experimental protocol and representation diagnostics. It then
provides paired masking cases and the two core prompt templates. The final
sections document the deterministic substring probe, the direct-answer probe,
the 40-instance side-information study, compute resources, and evaluation
scope.

\subsection{Unified Same-288 Evaluation}
\label{app:unified-evaluation}

All six solver-facing representations use the same 288 optimization tasks,
fixed \revision{Qwen3.5-397B code generator}, 1\% objective tolerance, and local execution
environment. The reconstruction targets are constructed independently of the
six representations. DeepSeek-V3.2 first identifies candidate numeric and
entity payloads from each original problem statement; the candidates are then
manually screened and frozen before attack evaluation. This independent
construction gives all representations the same target denominator without
using ExAb-OPT mappings or method-specific outputs. The resulting shared client
inventory contains 5,942 finite numeric targets and 704 normalized entity
targets. Reconstruction uses a model-matched Qwen3.5-397B attacker. Numeric and
entity recovery use one-to-one exact matching; unparseable responses contribute
zero hits under the fixed full denominator.

The attack protocol was fixed before inspecting the new outputs. It uses
temperature zero, a 4,000-token response limit, and one request
per task and representation. The attacker receives only the designated
solver-facing text and returns structured numeric and entity guesses, while
the client mapping and ground truth remain hidden. We report all 288 tasks,
per-benchmark results, response parsing coverage, and 10,000 task-cluster
bootstrap resamples. Tasks without a numeric or entity target are recorded as
coverage rather than inserted into that target-level denominator.
Direct prompts visibly contain the targets and yield 77.38\% exact-numeric
recall, which calibrates the extraction and structured-output behavior of this
fixed attacker. We therefore interpret matched same-attacker differences as
the primary evidence.

\begin{table}[htbp]
    \centering
    \scriptsize
    \renewcommand{\arraystretch}{1.00}
    \caption{Unified same-288 utility and reconstruction results (\%).
    Obj. reports downstream objective accuracy. Recovery columns report
    fixed-attacker target-level micro recall; lower is better.}
    \label{tab:unified-sixway-supp}
    \begin{tabular}{lccc}
        \toprule
        Representation & Obj. & Exact Num. & Exact Entity \\
        \midrule
        Direct          & 81.60 & 77.38 & 71.73 \\
        ExAb-OPT        & 78.82 & 24.03 & 10.09 \\
        Generic Masking & 73.61 & 23.43 & 11.22 \\
        Rule Masking    & 72.92 & 23.48 & 39.63 \\
        FPE             & 45.14 & 13.14 & 0.43 \\
        mLDP-style ($\epsilon=1$) & 27.08 & 35.19 & 1.14 \\
        \bottomrule
    \end{tabular}
\end{table}

\begin{table}[htbp]
    \centering
    \scriptsize
    \caption{Per-benchmark fixed-attacker recovery recall (\%) for the full Direct and
    ExAb-OPT prompt views. D and E denote Direct and ExAb-OPT; all cells use
    target-level micro recall within the named benchmark.}
    \label{tab:full-attack-by-dataset}
    \begin{tabular}{lrrrrr}
        \toprule
        Dataset & Tasks & \multicolumn{2}{c}{Exact Num.} &
        \multicolumn{2}{c}{Exact Entity} \\
        \cmidrule(lr){3-4}\cmidrule(lr){5-6}
        & & D & E & D & E \\
        \midrule
        NLP4LP     & 73 & 98.17 & 24.59 & 41.07 & 15.18 \\
        NL4OPT     & 64 & 97.77 & 21.88 & 40.38 & 18.27 \\
        IndustryOR & 25 & 79.46 & 41.58 & 69.49 & 15.25 \\
        MAMO       & 34 & 96.64 & 19.41 & 88.00 & 6.40 \\
        LogiOR     & 92 & 63.33 & 23.88 & 87.50 & 5.92 \\
        \bottomrule
    \end{tabular}
\end{table}

For Direct versus ExAb-OPT, the task-macro exact-numeric recall reduction is
65.58 points with a 10,000-replicate task-cluster bootstrap 95\% interval of
62.39--68.69. The exact-entity reduction is 49.28 points (41.39--56.90).
ExAb-OPT keyed exact numeric recovery is 9.96\%; keyed scoring requires both
the correct value and the correct placeholder identity.

\FloatBarrier
\subsection{Experimental Details and Prompt Templates}
\label{app:experimental-details}
This section collects the implementation and experimental information relevant to reproducibility.

\subsubsection{Main Experimental Settings}
\label{app:main-experimental-settings}
The mapping-backed executable abstraction stage uses a locally hosted
Qwen3-32B model. The external solver pool contains
Qwen3.5-397B, DeepSeek-V3.2, GPT-5.4-mini, Gemini-2.5-Flash, Grok-4.1-Fast, and
Kimi-K2.5. Model calls use temperature $0.0$ and a 32768-token output limit.
The controlled six-representation comparison fixes Qwen3.5-397B as the
external solver. Objective accuracy uses the relative-tolerance criterion in
the main text with $\tau=0.01$; this accommodates small numerical and
decimal-rounding differences in executed outputs.
\revision{When we also checked solver termination, variable bounds and
integrality, and feasibility under the generated constraints, 76.39\% of
Direct runs and 75.00\% of ExAb-OPT runs passed all checks, including
objective agreement.}

\subsubsection{Controlled Representation Construction}
\label{app:baseline-construction}
All six arms use the same external solver, local executor, target inventory,
and objective-scoring rule. They differ only in how the solver-facing
representation is constructed and how concrete values enter local execution.
Table~\ref{tab:baseline-construction} summarizes these operations.

\begin{table}[htb]
    \centering
    \scriptsize
    \renewcommand{\arraystretch}{1.04}
    \caption{Construction of the six controlled solver-facing
    representations.}
    \label{tab:baseline-construction}
    \begin{tabular}{@{}p{0.20\columnwidth}p{0.72\columnwidth}@{}}
        \toprule
        Method & Solver-facing transformation and local execution \\
        \midrule
        Direct &
        The original problem is sent unchanged; execution uses constants
        generated directly from the prompt. \\
        Generic Masking &
        A non-OR-aware LLM instruction replaces detected numeric and entity
        spans. Numeric values are retained in a client mapping and bound
        locally. \\
        Rule Masking &
        Deterministic numeric and entity surface rules assign placeholders.
        Numeric values use the same client-side binding backend as ExAb-OPT. \\
        ExAb-OPT &
        A local OR-aware instruction creates modality-specific references
        while retaining formulas, tables, and repeated-reference context.
        Numeric bindings remain local until execution. \\
        FPE &
        Oracle target spans receive keyed, format-compatible pseudonyms.
        Surrogates are presented during code generation and reversed in the
        returned code before local execution. \\
        mLDP-style &
        Oracle numeric spans receive metric-noised, format-compatible
        surrogates; entity pseudonyms are reversible, while perturbed numeric
        values are executed as received. \\
        \bottomrule
    \end{tabular}
\end{table}

Table~\ref{tab:appendix-dataset-stats} summarizes benchmark sizes. Privasis
entries show complete-case ExAb-OPT pairs over source records; the
deterministic Direct--ExAb-OPT substring comparisons use those paired
denominators.

\begin{table}[htb]
    \centering
    \small
    \caption{Dataset sizes used in the main evaluation.}
    \label{tab:appendix-dataset-stats}
    \begin{tabular}{lcc}
        \toprule
        \rule{0pt}{2.6ex}Dataset & Train & Test or Paired / Source \\
        \midrule
        NLP4LP & 169 & 73 \\
        NL4OPT & 149 & 64 \\
        IndustryOR & 57 & 25 \\
        MAMO ComplexLP & 77 & 34 \\
        LogiOR & -- & 92 \\
        \midrule
        Total & 452 & 288 \\
        \midrule
        Privasis Vanilla & -- & 719 / 1042 \\
        Privasis Hard & -- & 702 / 1149 \\
        \bottomrule
    \end{tabular}
\end{table}

\subsubsection{Direct-Recoverability Probe Implementation}
\label{app:privacy-leakage-probe}

\begin{figure}[htb]
    \centering
    \includegraphics[width=\linewidth]{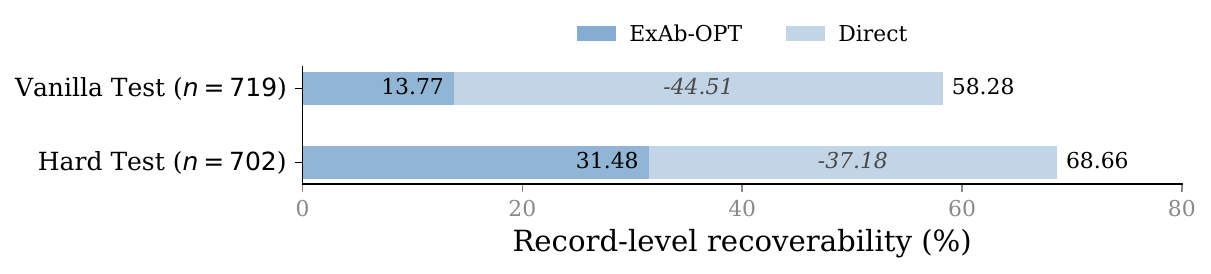}
    \caption{Auxiliary complete-case substring probe. ExAb-OPT removes 44.51
    and 37.18 percentage points of record-level annotated-target
    recoverability on Vanilla ($n=719$) and Hard ($n=702$), respectively.
    These method-specific complete cases are separate from the unified
    same-288 reconstruction evaluation.}
    \label{fig:leakage}
\end{figure}

The results in Figure~\ref{fig:leakage} use a deterministic substring-recovery
probe rather than an LLM judge. Each Privasis-derived Vanilla or Hard record
contains an original text field; we retain only records with an available
ExAb-OPT output for paired comparison.

For each record $i$, let $x_i$ denote the original text, let $\tilde{x}_i$ denote its abstracted text, and let $\mathcal{A}_i$ denote the annotated sensitive-attribute object. We define the target set $\mathcal{T}_i$ by traversing $\mathcal{A}_i$ and collecting all non-empty leaf values. If $\mathcal{A}_i$ contains a \texttt{selected} field, we traverse only the selected entries; otherwise, we traverse the full object. Boolean and null values are ignored.

Let $\nu(\cdot)$ be a normalization function that lowercases text, strips surrounding whitespace, and removes spaces. For abstracted text, we additionally collapse placeholder identifiers such as \texttt{NUM\_1} and \texttt{NOUN\_1} to their base forms \texttt{NUM} and \texttt{NOUN} before applying $\nu$, so that placeholder indices themselves are not counted as recovered sensitive content. The record-level recoverability indicator for representation $u_i \in \{x_i,\tilde{x}_i\}$ is then
\begin{equation}
R_i(u_i)=
\mathbf{1}\left[
\exists\, t \in \mathcal{T}_i
\;\text{s.t.}\;
\nu(t)\ \text{is a substring of}\ \nu(u_i)
\right].
\end{equation}
The reported record-level recoverability rate over an evaluation set $\mathcal{D}$ is
\begin{equation}
\mathrm{RecRate}(\mathcal{D},u)=
\frac{1}{|\mathcal{D}|}
\sum_{i \in \mathcal{D}} R_i(u_i),
\end{equation}
where $u_i=x_i$ for Direct and $u_i=\tilde{x}_i$ for ExAb-OPT. Of the
719/702 paired Vanilla/Hard records, 444/505 contain at least one extractable
target. This auxiliary probe isolates literal normalized substring
recoverability and complements the model-based reconstruction experiment.

\subsubsection{Automatic Abstraction Diagnostics}
\label{app:optimization-instance-audit}

We apply three automatic diagnostics to the original problem, abstracted
problem, and local mappings for all 288 optimization instances: payload
coverage, mapping usability, and numeric round-trip. Together, they test
whether payload values were withheld, referenced values remain locally
parseable, and the abstracted representation can be reconstructed
consistently. Numeric strings are normalized after Unicode normalization and
decimal parsing; placeholder indices such as \texttt{NUM\_7} and
\texttt{NOUN\_7} are excluded. To locate residuals, we align the original and
abstracted strings and count an occurrence only when it remains an
independently parseable numeric token in the aligned span.

For payload coverage, we deterministically exclude occurrences used as
mathematical subscripts or exponents, numbered-list markers, named entity
identifiers, index-set declarations, and table row or column identifiers. All
remaining occurrences are treated as numerical payloads. For dataset
$\mathcal{D}$, payload coverage is
\[
1-
\frac{\sum_{x\in\mathcal{D}} |R_{\mathrm{payload}}(x)|}
     {\sum_{x\in\mathcal{D}} |P_{\mathrm{payload}}(x)|},
\]
where $P_{\mathrm{payload}}(x)$ is the set of original payload occurrences and
$R_{\mathrm{payload}}(x)$ is the aligned subset that remains visible.
The denominator focuses the diagnostic on concrete optimization payloads
rather than mathematical notation or structural labels.

A numeric placeholder has a usable mapping when its key is present and its
mapping value can be parsed as a finite numeric value. Numeric round-trip is
successful when substituting the local numeric and noun mappings into the
abstracted prompt reproduces exactly the normalized multiset of original
numbers. Noun substitution is used here only to reconstruct the prompt for
audit; generated solver code consumes the numeric mapping, not the noun
mapping. Numeric round-trip is stricter than checking whether a solver returns
the correct objective and can expose representation errors that remain hidden
behind aggregate solver accuracy. These interface diagnostics complement the
method-independent reconstruction inventory: the former localize abstraction
and binding errors, while the latter measures what a fixed external attacker
can recover.

\begin{table}[htb]
    \centering
    \small
    \caption{Automatic abstraction diagnostics by benchmark (\%). Payload Cov.
    measures withheld numerical payloads; Usable Map measures locally parseable
    numeric bindings; Num. RT measures exact instance-level numeric
    round-trip.}
    \label{tab:instance-audit-supp}
    \begin{tabular}{lccc}
        \toprule
        Dataset & Payload Cov. & Usable Map & Num. RT \\
        \midrule
        NLP4LP     & 98.90 & 99.27  & 94.52 \\
        NL4OPT     & 95.63 & 100.00 & 93.75 \\
        IndustryOR & 93.78 & 99.75  & 60.00 \\
        MAMO       & 91.19 & 100.00 & 55.88 \\
        LogiOR     & 85.87 & 94.32  & 78.26 \\
        \midrule
        Macro & 93.07 & 98.67 & 76.48 \\
        \bottomrule
    \end{tabular}
\end{table}

Payload coverage reaches a 93.07\% macro average, and 98.67\% of numeric
references have usable local mappings. Numeric round-trip is more demanding:
its 76.48\% macro result identifies dataset-dependent consistency errors that
coverage and parseability alone would miss. The three signals therefore
provide complementary, automatically computable checks of the abstraction
interface.

\begin{table*}[htb]
\centering
\small
\caption{Representative interface issues localized by the automatic
diagnostics.}
\label{tab:optimization-audit-failures}
\begin{tabular}{@{}p{0.14\textwidth}p{0.16\textwidth}p{0.18\textwidth}p{0.42\textwidth}@{}}
\toprule
Dataset / Instance & Detected issue & Diagnostic signal & What the signal reveals \\
\midrule
LogiOR / T088 &
Empty abstraction &
0.00\% payload coverage &
The coverage check detects an unchanged prompt paired with empty mappings. \\

LogiOR / T064 &
Residual payload table &
2.50\% payload coverage &
Aligned residual detection localizes the unreplaced distance and demand tables. \\

IndustryOR / T013 &
Missing numeric binding &
Missing \texttt{NUM\_23} &
The reference check identifies a missing binding despite high payload coverage. \\
\bottomrule
\end{tabular}
\end{table*}

\subsubsection{Qualitative Comparison with Generic Masking}
\label{app:generic-masking-cases}

Table~\ref{tab:unified-sixway-supp} shows that Generic and Rule Masking reach
nearly the same fixed-attacker exact-numeric recall as ExAb-OPT but lower
objective accuracy.
To interpret this gap, Tables~\ref{tab:generic-masking-cases}
and~\ref{tab:rule-masking-cases} inspect paired cases where the same downstream
solver succeeds with ExAb-OPT but fails or returns an incorrect value under
surface masking. These examples isolate concrete mechanisms behind the
aggregate accuracy gap.

\begin{table*}[htb]
\centering
\scriptsize
\renewcommand{\arraystretch}{1.03}
\caption{Paired qualitative comparison between Generic Masking and ExAb-OPT. Each case uses the same task and the same downstream solver, DeepSeek-V3.2.}
\label{tab:generic-masking-cases}
\begin{tabular}{p{0.47\textwidth}|p{0.47\textwidth}}
\toprule
\textbf{Generic Masking} & \textbf{ExAb-OPT} \\
\midrule
\multicolumn{2}{p{0.96\textwidth}}{\cellcolor{gray!20}\textbf{Case 1 -- Formula structure:} success probability $p = 1 - 0.00005d^2$ in a healthcare location problem; ground truth $17.0$.} \\
\textbf{Prompt:} formula becomes $p=\texttt{NUM\_4}d^2$; subtraction is dropped. \newline
\textbf{Map:} $\texttt{NUM\_4}\mapsto [1,5{\times}10^{-5}]$, collapsing two constants into one placeholder. \newline
\textbf{Output:} None. &
\textbf{Prompt:} formula remains $p=\texttt{NUM\_4}-\texttt{NUM\_5}d^2$. \newline
\textbf{Map:} $\texttt{NUM\_4}\mapsto 1$, $\texttt{NUM\_5}\mapsto 5{\times}10^{-5}$. \newline
\textbf{Output:} $17.0$. \\
\multicolumn{2}{p{0.96\textwidth}}{\emph{Analysis:} Formula constants have distinct computational roles. Collapsing constants or dropping operators makes the original executable formula unrecoverable from the masked prompt and mapping.} \\
\midrule
\multicolumn{2}{p{0.96\textwidth}}{\cellcolor{gray!20}\textbf{Case 2 -- Table alignment:} $5{\times}10$ distance matrix in a logistics transfer-center problem; ground truth $35.0$.} \\
\textbf{Prompt:} Column IDs, row IDs, and distance values all become \texttt{NUM\_*}. \newline
\textbf{Map:} outlet headers and candidate row IDs share the stream with distance coefficients. \newline
\textbf{Output:} $28.0$. &
\textbf{Prompt:} Row and column identifiers remain table structure. \newline
\textbf{Map:} distance entries $\mapsto$ \texttt{NUM\_*}; row/column identifiers $\mapsto$ structure. \newline
\textbf{Output:} $35.0$. \\
\multicolumn{2}{p{0.96\textwidth}}{\emph{Analysis:} Keeping row and column identifiers in context while separately binding distance coefficients preserves the table alignment required by the generated optimization model.} \\
\bottomrule
\end{tabular}
\end{table*}

Taken together, these paired cases show that Generic Masking can reduce
recoverability while disrupting formula identity and table alignment.
In these examples, ExAb-OPT retains more of the surrounding executable context
under a local numeric mapping.

Table~\ref{tab:rule-masking-cases} provides the analogous comparison against
Rule Masking. The deterministic baseline often replaces enumeration labels
and table identifiers without distinguishing structural markers from
optimization parameters.

\begin{table*}[htb]
\centering
\scriptsize
\renewcommand{\arraystretch}{1.03}
\caption{Paired qualitative comparison between Rule Masking and ExAb-OPT. Each case uses the same task and the same downstream solver, DeepSeek-V3.2.}
\label{tab:rule-masking-cases}
\begin{tabular}{p{0.47\textwidth}|p{0.47\textwidth}}
\toprule
\textbf{Rule Masking} & \textbf{ExAb-OPT} \\
\midrule
\multicolumn{2}{p{0.96\textwidth}}{\cellcolor{gray!20}\textbf{Case 1 -- Project enumeration pollution:} projects (1)--(4) in multi-year investment planning; ground truth $964640.0$.} \\
\textbf{Prompt:} project labels become \texttt{(NUM\_3)}, \texttt{(NUM\_6)}, \texttt{(NUM\_9)}, and \texttt{(NUM\_12)}. \newline
\textbf{Map:} \texttt{NUM\_3}$\mapsto 1$, \texttt{NUM\_6}$\mapsto 2$, \texttt{NUM\_9}$\mapsto 3$, \texttt{NUM\_12}$\mapsto 4$; these are interleaved with returns and limits. \newline
\textbf{Output:} $1288640.0$. &
\textbf{Prompt:} project numbering remains structural, while financial quantities are abstracted. \newline
\textbf{Map:} \texttt{NUM\_3}$\mapsto 20\%$, \texttt{NUM\_4}$\mapsto 150\%$, \texttt{NUM\_5}$\mapsto 120000$, \texttt{NUM\_9}$\mapsto 100000$. \newline
\textbf{Output:} $964640.0$. \\
\multicolumn{2}{p{0.96\textwidth}}{\emph{Analysis:} ExAb-OPT keeps the project enumeration in context while binding the financial quantities separately, preserving the structure needed to recover the correct objective.} \\
\midrule
\multicolumn{2}{p{0.96\textwidth}}{\cellcolor{gray!20}\textbf{Case 2 -- Table-label duplication:} quarterly production table labeled ``Table 1-10''; ground truth $10755.0$.} \\
\textbf{Prompt:} the same table label is remapped twice as \texttt{Table NUM\_1-NUM\_2} and \texttt{Table NUM\_3-NUM\_4}. \newline
\textbf{Map:} \texttt{NUM\_1}$\mapsto 1$, \texttt{NUM\_2}$\mapsto 10$, \texttt{NUM\_3}$\mapsto 1$, \texttt{NUM\_4}$\mapsto 10$ before table entries. \newline
\textbf{Output:} $24505.0$. &
\textbf{Prompt:} the repeated table label reuses the same placeholders and product roles are kept stable. \newline
\textbf{Map:} \texttt{NUM\_1}$\mapsto 1$, \texttt{NUM\_2}$\mapsto 10$ for the label; \texttt{NUM\_7}$\mapsto 1500$, \texttt{NUM\_8}$\mapsto 1000$ begin the demand table. \newline
\textbf{Output:} $10755.0$. \\
\multicolumn{2}{p{0.96\textwidth}}{\emph{Analysis:} Repeated structural numbers should reuse mappings; otherwise table metadata shifts the downstream parameter contract.} \\
\bottomrule
\end{tabular}
\end{table*}

\FloatBarrier
\subsubsection{Prompt Templates}
\label{app:prompt-templates}
The pipeline uses one prompt for local mapping-backed abstraction and one for
external code generation over the abstracted prompt. The excerpts below retain
the instructions that define the representation and local binding interface.

\noindent\textbf{Prompt 1: Local Executable Abstraction}

\begin{tcolorbox}[
    breakable,
    colback=gray!5,
    colframe=gray!50,
    title=\textbf{\textsc{Input}: Original Problem Description},
    arc=2mm
]
\textbf{System Prompt.}

You are a privacy protection expert. Your task is to abstract sensitive information in optimization problems while preserving the problem's executable structure.

\textbf{Two types of sensitive information:}

1. \textbf{Numbers} $\rightarrow$ \texttt{NUM\_1}, \texttt{NUM\_2}, \texttt{NUM\_3}...

   ...

   Rules:

   - Assign \texttt{NUM\_*} based on semantic meaning, not just counting occurrences
   - Same number may represent DIFFERENT things $\rightarrow$ use different \texttt{NUM\_*}
   - Repeated mentions of the same semantic parameter should reuse the same \texttt{NUM\_*} placeholder
   - Distinct original numeric values should not share a \texttt{NUM\_*} key
   - Table cells: count EACH cell as a separate number

2. \textbf{Sensitive Nouns} $\rightarrow$ \texttt{NOUN\_1}, \texttt{NOUN\_2}, \texttt{NOUN\_3}...

   ...

   Extract the FULL noun phrase including its type:

   - Named entities, facilities, products, suppliers, customers, assets, and organization names

   ...

   Rules:

   - Replace the FULL noun phrase, including its type, with \texttt{NOUN\_*}
   - SAME noun phrase appearing multiple times $\rightarrow$ SAME placeholder
   - Each UNIQUE noun phrase gets ONE placeholder
   - Be aggressive: replace as many sensitive noun phrases as possible. When in doubt, replace the noun phrase unless it falls under the \textbf{DO NOT extract} list.
   - Also replace concrete object nouns when they refer to a specific item or asset (e.g., a specific building, facility, document, product name, equipment name, or physical asset).

...

\textbf{Critical Rules:}

1. \textbf{sanitized\_question must contain the COMPLETE problem} -- every paragraph, ``Given Data'', tables, lists, and the final question. Do NOT summarize or omit any part.

2. \textbf{Preserve the optimization structure.} Keep tables, lists, algebraic expressions, units, ratios, and constraint relationships in place. Only replace sensitive values and names with placeholders.

...

\textbf{Processing Order:}

1. Replace all numeric parameters first $\rightarrow$ \texttt{NUM\_*}

2. Then replace all sensitive nouns $\rightarrow$ \texttt{NOUN\_*}

\textbf{Output Format}

Return a valid JSON object ONLY. No markdown, no explanations.

\texttt{\{}

\texttt{"sanitized\_question": "...",}

\texttt{"numbers\_mapping": \{"NUM\_1": original\_value, ...\},}

\texttt{"nouns\_mapping": \{"NOUN\_1": "original\_string", ...\}}

\texttt{\}}

...

\medskip
\textbf{User Prompt.}

Sanitize the following optimization problem:

\texttt{<Problem Description>}

\texttt{\{question\}}

\texttt{</Problem Description>}

Replace:

1. Numbers $\rightarrow$ \texttt{NUM\_1}, \texttt{NUM\_2}, ... (MUST replace EVERY number; no exceptions)

2. Sensitive nouns $\rightarrow$ \texttt{NOUN\_1}, \texttt{NOUN\_2}, ... (be aggressive; replace as many sensitive noun phrases as possible, unless in the DO NOT extract list)

Output JSON with \texttt{sanitized\_question}, \texttt{numbers\_mapping}, and \texttt{nouns\_mapping}.
\end{tcolorbox}

\medskip
\noindent\textbf{Prompt 2: Abstracted-Prompt Solver}

\begin{tcolorbox}[
    breakable,
    colback=gray!5,
    colframe=gray!50,
    title=\textbf{\textsc{Input}: Abstracted Problem Description},
    arc=2mm
]
\textbf{System Prompt.}

You are an expert in operations research and optimization modeling. You convert natural language optimization problems into executable Pyomo code.

\textbf{Step-by-Step Instructions}

\textbf{Step 1: Problem Analysis and Modeling}

\textbf{1.1 Decision Variables:}

- Identify quantities to determine, types (continuous/integer/binary).
- Treat countable decisions as integer variables unless the problem clearly indicates continuous quantities.
- Use binary for yes/no decisions.

\textbf{1.2 Objective:} maximize or minimize; expression; linear/quadratic/nonlinear.

\textbf{1.3 Constraints:}

- Evaluate the feasibility of every constraint.
- Use \texttt{>=} or \texttt{<=} instead of \texttt{==} when data might not perfectly balance (slack-first rule).
- List all equality/inequality constraints, bounds, logical constraints.

...

\textbf{Step 2: Formulation Strategy}

\textbf{2.1 Linearity:} Prefer linear or mixed-integer linear formulations when valid. Linearize products, fixed costs, and max/min terms when possible.

\textbf{2.2 Solver:} Use \textbf{only} \texttt{'gurobi'} or \texttt{'ipopt'}. Use \texttt{'gurobi'} for linear/MILP; \texttt{'ipopt'} only for nonlinear.

\textbf{Step 3: Code Generation}

- Import \texttt{pyomo.environ as pyo}, create \texttt{ConcreteModel()}, define variables/objective/constraints, solve.
- \textbf{CRITICAL -- print format:} Print the final objective value with exactly:

\texttt{print(f"Optimal value: \{pyo.value(model.obj)\}")}

- Do NOT use ``Objective Function Value:'', ``Optimal Solution:'', ``Result:'', ``Value:'', or bare number.

\textbf{Required Output Format}

You MUST respond in this exact structure:

\texttt{\#\# Modeling Analysis}

\texttt{\#\#\# Decision Variables}

\texttt{\#\#\# Objective Function}

\texttt{\#\#\# Constraints}

\texttt{\#\#\# Parameters and Data}

\texttt{\#\# Code}

\medskip
\textbf{User Prompt.}

\texttt{<Problem Description (with Privacy Placeholders)>}

\texttt{\{sanitized\_question\}}

\texttt{</Problem Description>}

\textbf{\#\# CRITICAL: Read Data from JSON Files}

The problem description uses number placeholders (\texttt{NUM\_*}). You \textbf{must} load their actual values from a JSON file in the \textbf{same directory as your script}.

\textbf{numbers.json} contains the actual numeric values for all \texttt{NUM\_*} placeholders.

\textbf{Example code to load data:}

\texttt{import json}

\texttt{with open('numbers.json', 'r') as f:}

\texttt{\ \ \ \ num = json.load(f)}

\texttt{\# Use num['NUM\_1'] etc. in your model}

Do NOT hardcode values that appear as \texttt{NUM\_*} in the problem description.

...

\end{tcolorbox}
The artifact contains the corresponding machine-readable prompt templates and
the scripts used for abstraction and solver generation. Ellipses above omit
repetitive formatting examples, not additional representation types.

\subsection{Auxiliary Recovery Analyses}
\label{app:additional-results}

\subsubsection{Direct-Answer Probe}
\label{app:exposure-probe}
Public optimization benchmarks create the possibility of answer familiarity as
models are updated. We use a direct-answer exposure probe as a sensitivity
check: it asks each model for the final answer without the optimization
analysis and code-generation process.

We compare direct-answer probe accuracy with true optimization-solving
accuracy as an auxiliary model-selection check. For most models, the two are
positively correlated, as stronger models often perform better on both direct
answer guessing and full problem solving. At the same time, three models stand
out as clear positive outliers: Gemini-3-Flash, Gemini-3.1-Flash-Lite, and
GLM-5.1. Their direct-answer probe accuracies are 19.2\%, 16.7\%, and 16.0\%,
respectively, which are unusually high relative to their solving accuracies.
We mark these models as answer-familiarity outliers in this auxiliary check.

The main pool---Qwen3.5-397B, DeepSeek-V3.2, GPT-5.4-mini,
Gemini-2.5-Flash, Grok-4.1-Fast, and Kimi-K2.5---combines strong
optimization-solving accuracy with substantially lower direct-answer probe
accuracy. Their capability advantage therefore remains visible when simple
answer recall is separated from formulation and code generation.

\subsubsection{Deterministic Substring Pairing}
\label{app:leakage-significance}

For each complete-case record, we pair the Direct and ExAb-OPT binary
recoverability outcomes from Appendix~\ref{app:privacy-leakage-probe}.
Table~\ref{tab:leakage-significance} reports the paired transition counts,
making the direction of each representation change explicit.

\begin{table}[htb]
    \centering
    \small
    \caption{Complete-case record-level substring recoverability. Removed
    counts Direct-recoverable records no longer recoverable after abstraction;
    Introduced is the reverse discordance.}
    \label{tab:leakage-significance}
    \resizebox{\columnwidth}{!}{
    \begin{tabular}{lrrrrr}
        \toprule
        \rule{0pt}{2.6ex}Dataset & Paired N & Direct & ExAb-OPT & Removed & Introduced \\
        \midrule
        Vanilla Test & 719 & 58.28 & 13.77 & 320 & 0 \\
        Hard Test & 702 & 68.66 & 31.48 & 261 & 0 \\
        \bottomrule
    \end{tabular}
    }
\end{table}

The transitions consistently favor abstraction: 320 Vanilla and 261 Hard
records move from Direct-recoverable to unrecoverable, with no transitions in
the reverse direction under this deterministic probe.

\FloatBarrier
\subsubsection{Side-Information Mechanism Study ($n=40$)}
\label{app:semantic-reconstruction}

The all-288 attack in Appendix~\ref{app:unified-evaluation} evaluates the
initial solver-facing representation. This separate mechanism study asks
whether generated code or the final objective adds recovery information.
Before collecting responses, we fixed a stratified sample of eight
complete-case instances per benchmark (40 total). Eligible instances had
complete, finite numeric mappings, exact numeric round-trip, and no aligned
high-risk numeric residual under the representation diagnostics. These
criteria create a controlled clean-interface subset that isolates information
added by code and objective outputs. We then fixed five views
per instance, prompts, ground truth, one-to-one scorer, and a
10,000-replicate task-cluster bootstrap. The views are Direct, Generic Masking,
ExAb-OPT, ExAb-OPT plus generated code, and the latter plus the final
objective. A model-matched Qwen3.5-397B attacker returns one best numeric or
entity guess per visible or inferable field. Exact numeric and entity matching
uses one-to-one assignment; precision and F1 expose over-guessing. For the
three ExAb-OPT views, keyed metrics additionally require the correct
\texttt{NUM\_*} or \texttt{NOUN\_*} association. All 200 responses parse
successfully and preserve the frozen request hashes.

\begin{table}[htb]
    \centering
    \scriptsize
    \renewcommand{\arraystretch}{1.00}
    \caption{Model-matched reconstruction attack (\%). Exact Num. reports
    micro recall/precision/F1; Exact Entity reports micro recall.}
    \label{tab:semantic-attack-unkeyed}
    \begin{tabular}{lcc}
        \toprule
        View & Exact Num. R/P/F1 & Exact Entity \\
        \midrule
        Direct & 92.38/97.10/94.68 & 76.72 \\
        \rowcolor{gray!20}
        Generic Masking & 29.57/29.88/29.72 & 20.69 \\
        ExAb-OPT & 24.57/26.49/25.49 & 12.93 \\
        \rowcolor{gray!20}
        + Code & 24.70/26.63/25.63 & 10.34 \\
        + Code + Obj. & 23.78/25.75/24.73 & 9.48 \\
        \bottomrule
    \end{tabular}
\end{table}

\begin{table}[htb]
    \centering
    \scriptsize
    \renewcommand{\arraystretch}{1.00}
    \caption{Field-level keyed recovery for ExAb-OPT views. Cells report
    micro recall with task-cluster bootstrap 95\% confidence intervals.
    Keyed recovery requires both the value and its placeholder identity.}
    \label{tab:semantic-attack-keyed}
    \begin{tabular}{lcc}
        \toprule
        View & Exact Num. & Exact Entity \\
        \midrule
        ExAb-OPT
        & 10.78 [6.44, 16.10] & 7.76 [2.33, 15.08] \\
        \rowcolor{gray!20}
        + Code
        & 10.38 [6.70, 15.01] & 6.90 [2.11, 13.33] \\
        + Code + Obj.
        & 10.25 [6.56, 15.10] & 6.03 [1.44, 12.61] \\
        \bottomrule
    \end{tabular}
\end{table}

Direct exceeds ExAb-OPT by 68.20 points in task-macro exact numeric recall
(95\% CI: 59.69--76.21). Generic Masking exceeds ExAb-OPT by 5.24 points
(1.37--9.62) under the same unkeyed metric. The paired keyed differences for
ExAb-OPT + Code minus ExAb-OPT and for +Objective minus +Code are
0.99 points ($-1.85$--3.72) and $-0.85$ points ($-3.79$--2.41),
respectively. Both intervals include zero, indicating that the saved code and
objective add no measurable exact recovery under this controlled protocol.

\FloatBarrier
\subsection{Compute Resources}
\label{app:compute-resources}
The abstraction model runs on a local GPU server, while external solver and
attacker calls use hosted model APIs. Table~\ref{tab:compute-resources}
summarizes the local hardware used for the reported experiments.

\revision{We separately profiled local abstraction on 20 tasks, four per
benchmark. With quantized Qwen3-32B on one A100-40GB GPU, warm abstraction
averaged 15.1 seconds per task and peak GPU memory usage was 27.3 GiB.}

\begin{table}[htb]
    \centering
    \small
    \caption{Local compute resources used in the experiments.}
    \label{tab:compute-resources}
    \begin{tabular}{p{0.20\linewidth}p{0.64\linewidth}}
        \toprule
        \rule{0pt}{2.6ex}Resource & Usage \\
        \midrule
        Local GPU server & Hosted Qwen3-32B abstraction; Ubuntu 22.04.5 LTS; 4 $\times$ NVIDIA A100-SXM4-40GB \\
        Local Mac mini & Apple M4 (2024), 16 GB memory; scoring, analysis, and figure generation \\
        \bottomrule
    \end{tabular}
\end{table}

\FloatBarrier

We issue up to 10 parallel external requests. Hardware and concurrency provide
stable reproducibility anchors across changes in provider queueing, latency,
and pricing.

\subsection{Scope and Future Evaluation}
\label{sec:limitations}
\paragraph{Recovery scope.}
The deterministic Privasis probe measures literal target substrings, while the
all-288 experiment measures recall realized by a fixed Qwen3.5-397B attacker.
The 77.38\% recall on plaintext Direct prompts calibrates the influence of
extraction, structured output, and parsing on absolute scores; matched
same-attacker contrasts isolate the representation change. Future evaluations
can add hybrid deterministic--LLM attackers and prompt-free benchmark priors
to separate representation-conditioned inference from public-benchmark
familiarity.

\paragraph{Interface diagnostics.}
ExAb-OPT currently represents numeric and entity modalities, while the
automatic diagnostics localize missing bindings, numeric round-trip
mismatches, and visible residuals. Canonical-formulation comparison and
independently annotated entity spans would extend these checks to parameter
alignment and semantic equivalence. The prespecified 40-instance study
isolates incremental recovery from generated code and objectives on a clean
interface subset; adaptive and repeated-interaction studies provide a natural
next evaluation.

\paragraph{Deployment dimensions.}
The reported implementation fixes Qwen3-32B as the local abstraction model and
focuses on the initial solver-facing representation. A local-model
size--quality--latency curve would quantify how far the abstraction role can be
compressed, while a full-interaction audit would cover repeated queries,
generated code, execution logs, and repair messages. These extensions build on
the representation-level utility and recovery measurements established here.

\end{document}